\documentclass[runningheads]{llncs}
\usepackage[T1]{fontenc}
\usepackage{graphicx}
\usepackage{hyperref}
\usepackage{color}

\usepackage{amsmath}  %
\usepackage{makecell} %
\usepackage[english]{babel}

\usepackage{placeins}

\usepackage[subtle]{savetrees}
\usepackage{multirow}

\definecolor{gray}{rgb}{0.4,0.4,0.4}
\definecolor{darkblue}{rgb}{0.0,0.0,0.6}
\definecolor{cyan}{rgb}{0.0,0.6,0.6}
\usepackage{listings}
\usepackage{lmodern}

\lstdefinelanguage{sparql}
{
    language=sql, %
    morekeywords={
    prefix,
    filter,
    a,
    inc,
    @prefix,
    ask
},
    sensitive=false, %
    morecomment=[l]{\#\#}, %
    moredelim=**[is][\color{red}]{@@@}{@@@},  %
    moredelim=**[is][\itshape]{***}{***},  %
    literate=*
        {!=}{{{\color{codepurple}\textbf{!=}}}}2
}

\begin{document}

    \title{A Wikidata-based Workflow for Entity Reconciliation Strategies Evaluation: A Study on Early Modern Polish Personal Names}

    \titlerunning{A Wikidata-based Workflow for ER Strategies Evaluation \ldots}

    \author{Luiz~do~Valle~Miranda\orcidID{0000-0003-1838-5693} \and
    Maciej Mozolewski\orcidID{0000-0003-4227-3894} \and
    Krzysztof Kutt\orcidID{0000-0001-5453-9763} \and
    Grzegorz~J.~Nalepa\orcidID{0000-0002-8182-4225}}

    \authorrunning{L. do Valle Miranda et al.}

    \institute{Department of Human-Centered Artificial Intelligence, Institute of Applied Computer Science, Faculty of Physics, Astronomy and Applied Computer Science, Jagiellonian University, prof. Stanis\l{}awa \L{}ojasiewicza 11, 30-348 Krak\'{o}w, Poland\\
    \email{\{luiz.miranda,m.mozolewski,krzysztof.kutt,grzegorz.j.nalepa\}@uj.edu.pl}}

    \maketitle              %

    \begin{abstract}
        Entity Reconciliation (ER) in Cultural Heritage often faces the problem of fragmented collections and inconsistent naming conventions.
        This paper presents a workflow for evaluating ER strategies, focusing on the complex case of early modern Polish personal names.
        Leveraging Wikidata's vast network of multilingual aliases, we construct a validation dataset of nearly 10,000 label--alias pairs. %
        To address the specific variation of multi-part historical names, we introduce a novel component-wise coverage threshold strategy.
        Under this framework, we benchmark classical string metrics, such as Levenshtein and Jaro-Winkler, and phonetic algorithms like Beider-Morse and Daitch-Mokotoff.
        Our results demonstrate that supervised ensembles, particularly Random Forest and Gradient-Boosted Decision Trees, consistently outperform individual metrics.
        Comparison against a state-of-the-art multilingual Transformer (LaBSE) reveals that while the latter maximizes recall, it struggles with precision under limited data regimes and demands high computational resources.
        In contrast, tree-based classifiers offer a highly efficient alternative that remains transparent, explainable, and effective even when trained on small data samples.
        We conclude by discussing Wikidata's potential for scalable ER benchmarks. %

    \end{abstract}

    \section{Introduction}

    The continuous process of data digitization and publication has led to the emergence of numerous digital collections, characterized by diverse structures and naming conventions.
    To effectively harness the value of this growing body of data, it is essential to integrate these collections and infer a common structure, including identifying correspondences across datasets.
    A fundamental challenge in this integration process is entity reconciliation (ER)—the task of identifying records across different datasets that refer to the same real-world object.

    Workflows for ER can incorporate modules based on various frameworks, such as algorithm-based, graph-based, probabilistic, and learning-based approaches (see~\cite{enriques2017_reconciliation}).
    The choice of a suitable solution depends on several factors, including the structure of the datasets, the data types of the records to be linked, the availability of background knowledge in the relevant domain, and specific application requirements.
    A common scenario involves matching string-based information across heterogeneous datasets, %
    with solutions independent of the data structure or domain-specific knowledge.
    In such cases, algorithm-based approaches---such as string similarity metrics %
    or phonetic algorithms%
    ---are frequently employed due to their simplicity%
    ~\cite{Bryer2021_analysis,DOVAL2018213,KoneruVarol2020,varada-etal-2020-using}.

    However, classical string metrics often fail to capture semantic equivalence when aliases share little lexical overlap~\cite{Mudgal2018DeepMatcher}.
    To address this, Transformer-based language models %
    emerged%
    , mapping entity strings into dense vector spaces where similarity correlates with semantic proximity~\cite{Li2020Ditto}.
    The Language-Agnostic BERT Sentence Embedding (LaBSE)~\cite{Feng2022LaBSE} model is particularly promising for cultural heritage (CH),
    as its pre-training on over one hundred languages makes it robust to the multilingual variations, typical of early modern historical records.

    A critical factor in deciding which algorithms %
    to include in a reconciliation workflow for a data integration project is the evaluation of their performance on a representative validation dataset.
    While such a dataset can be manually constructed, this process is %
    time-consuming and labor-intensive.
    Alternatively, synthetically introducing noise or perturbations into an existing dataset can simulate variation.
    However, the introduced errors may not accurately reflect the real-world causes of variation for the specific project, such as the specific heterogeneity in data sources %
    or entry practices (see~\cite{Bryer2021_analysis}).

    This paper presents a workflow for evaluating strategies for ER, leveraging interoperable knowledge bases—specifically using Wikidata as a reference source.
    The case study %
    addresses the challenge of matching personal names across heterogeneous datasets. Code corresponding to the analyses performed for this article can be found in \url{https://github.com/luizdovalle2/ER-Wikidata-WF}.

    The remainder of the paper provides an overview of role of ER in the CH domain.
    Second, we present the context of our specific problem: matching names across Polish cultural heritage institutions, followed by the translation of our context into a Wikidata SPARQL query.
    We then present the evaluation of the algorithm-based ER strategies and propose a combination of different metrics using tree-based ensembles. %
    Furthermore, we extend the evaluation to include a fine-tuned LaBSE model as a theoretical performance ``upper bound''.
    We investigate whether the semantic capabilities of such massive neural architectures justify their significantly higher computational costs and lower transparency compared to classical lexical methods.
    The paper concludes with a summary of findings and directions for future work.

    \section{Entity Reconciliation (not only) in Cultural Heritage}

    A prominent method for reconciling personal names from different cultural heritage institutions is by matching independent resources to the same value in an authority file,
    like
    Virtual International Authority File (VIAF)
    and Library of Congress Name Authority File (LCNAF)~\cite{Heng02012022,tian2021name}
    to name two of the most commonly used.
    While VIAF and LCNAF are centered around CH resources, Wikidata provides a more generalized, crowdsourced alternative that encompasses other domains of knowledge, that enables interoperability between diverse databases, allowing automated systems to recognize and analyze relationships across multiple sources~\cite{stinson2016wikidataglam,Zhu02012023}.

    Despite Wikidata's prominence as a LD platform---with over 119 million items as of November 2025\footnote{\url{https://www.wikidata.org/wiki/Wikidata:Statistics}, accessed November 30, 2025}---its coverage exhibits significant disparities.
    These imbalances manifest in areas such as multilinguality (e.g., uneven representation of entities across languages) and niche domains (e.g., specialized cultural or scientific topics)~\cite{kaffee_2017_glimpse,zhao2022wikidata_dh}.
    In cases where personal records from different bases need to be reconciled without the possibility of matching to authority control resources, one alternative are algorithm-based workflows for ER.

    Bryer et al.~\cite{Bryer2021_analysis} conducted a comprehensive evaluation of algorithmic methods for reconciling book titles.
    With a dataset of 5.8 million records they analyzed the accuracy of reconciliation using string similarity metrics from several algorithms. %
    However, one limitation against generalizing over Bryer et al.'s study is its reliance on a pre-processed dataset, which may not fully capture %
    challenges in ER for other contexts.
    In contrast, %
    \cite{kouki2019_er} proposed an ER workflow using public Wikidata data, applying machine learning methods %
    for familial network resolution.
    While their approach demonstrates a structured framework for ER experiments, it does not explicitly exploit the semantic relationships between entity labels and their aliases, a potentially valuable feature for improving disambiguation.

    Thus, even when entities are absent from Wikidata, its expansive knowledge base can still enhance ER processes.
    While Wikidata has been utilized for constructing ER benchmark datasets, no prior work has specifically applied these techniques in CH domain---particularly to personal name headings. %
    Their reconciliation
    is especially error-prone because variations in spelling, linguistic nuances, and alias relationships are fundamentally shaped by their source context.
    The institutional or cultural origin of a name pair—whether from library catalogs, archival records, or biographical databases—precisely determines the structure of these errors (e.g., %
    translation discrepancies, or local cataloging conventions).
    Wikidata's structured data on alternative names and transliterations can provide a robust specialized dataset for experimenting and deciding on the best solution having a certain context for the target ER dataset.
    By experimenting with datasets capturing the context-dependent error patterns, a Wikidata-based ER pipeline can help decide on reconciliation methods that adapt to the specific challenges posed by different cultural heritage domains and applications.

    The landscape of ER %
    evolved significantly with the transition from manual feature engineering to deep learning architectures.
    According to%
    ~\cite{Mudgal2018DeepMatcher}, deep neural models can automatically learn distributed representations of entity records, significantly outperforming traditional rule-based systems on textual data.
    This paradigm shift was accelerated by the introduction of pre-trained language models like BERT~\cite{Devlin2019}, which enable context-aware matching.
    Building on this, systems such as Ditto%
    ~\cite{Li2020Ditto}, fine-tune Transformer architectures to treat entity matching as a sequence classification task, achieving state-of-the-art results on standard benchmarks.
    However, the computational cost %
    often limits their scalability. %
    To address this %
    bottleneck, %
    \cite{Reimers2019SBERT} introduces Sentence-BERT (SBERT), a bi-encoder framework that derives fixed-size embeddings for input strings independently.
    This approach allows for the efficient computation of semantic similarity via cosine distance, making neural ER feasible for larger datasets while retaining much of the representational power of deep models.

    In the context of CH%
    , the challenge is further compounded by linguistic diversity.
    Early multilingual embedding models, such as LASER~\cite{Artetxe2019}, enabled zero-shot transfer across languages, but have %
    been superseded by more robust architectures.
    Specifically, the %
    LaBSE model by Feng et al.~\cite{Feng2022LaBSE} supports over $109$ languages, aligning disparate labels (e.g., in Latin, Polish, and German) into a shared vector space.
    Recent studies~\cite{Amaral2022,Tang2020} %
    demonstrate that embedding-based methods significantly outperform statistical string alignment for cross-lingual %
    ER in knowledge graphs like Wikidata.
    Nevertheless, applying these massive models to the nuances of historical personal names remains a non-trivial task~\cite{Piotrowski2021Historical}, necessitating a rigorous evaluation of whether their semantic capabilities justify the resource overhead compared to classical ensembles.

    \section{Defining a Context: the CHExRISH Project}

    The Jagiellonian University (JU), Poland's oldest university and among the world's oldest continuously operating institutions, houses a diverse collection of CH artifacts connected to its more than 600 years history.
    Data concerning JU heritage resources are currently %
    stored and analyzed separately in different units, including the Archive (AUJ), the Museum (MUJ), and the Library (BJ). Additionally, each unit %
    models, %
    stores %
    and %
    gives access to data %
    in its own way. %

    The prototypical unification of these data in the Jagiellonian University Heritage Metadata Portal (JUHMP)
    with unified browsing and searching capabilities
    is one of the goals of the ongoing CHExRISH project\footnote{\url{https://chexrish.id.uj.edu.pl/}}.
    A first prototype%
    ~\cite{miranda2025_cidoccrm} has been implemented for 10 manually mapped records between the AUJ's Corpus Academicum Cracoviense\footnote{\url{https://cac.historia.uj.edu.pl/}} (CAC) and BJ's Jagiellonian Digital Library\footnote{\url{https://jbc.bj.uj.edu.pl/dlibra} } (JDL).
    \begin{figure}[tp]
        \centering
        \includegraphics[width=0.75\linewidth]{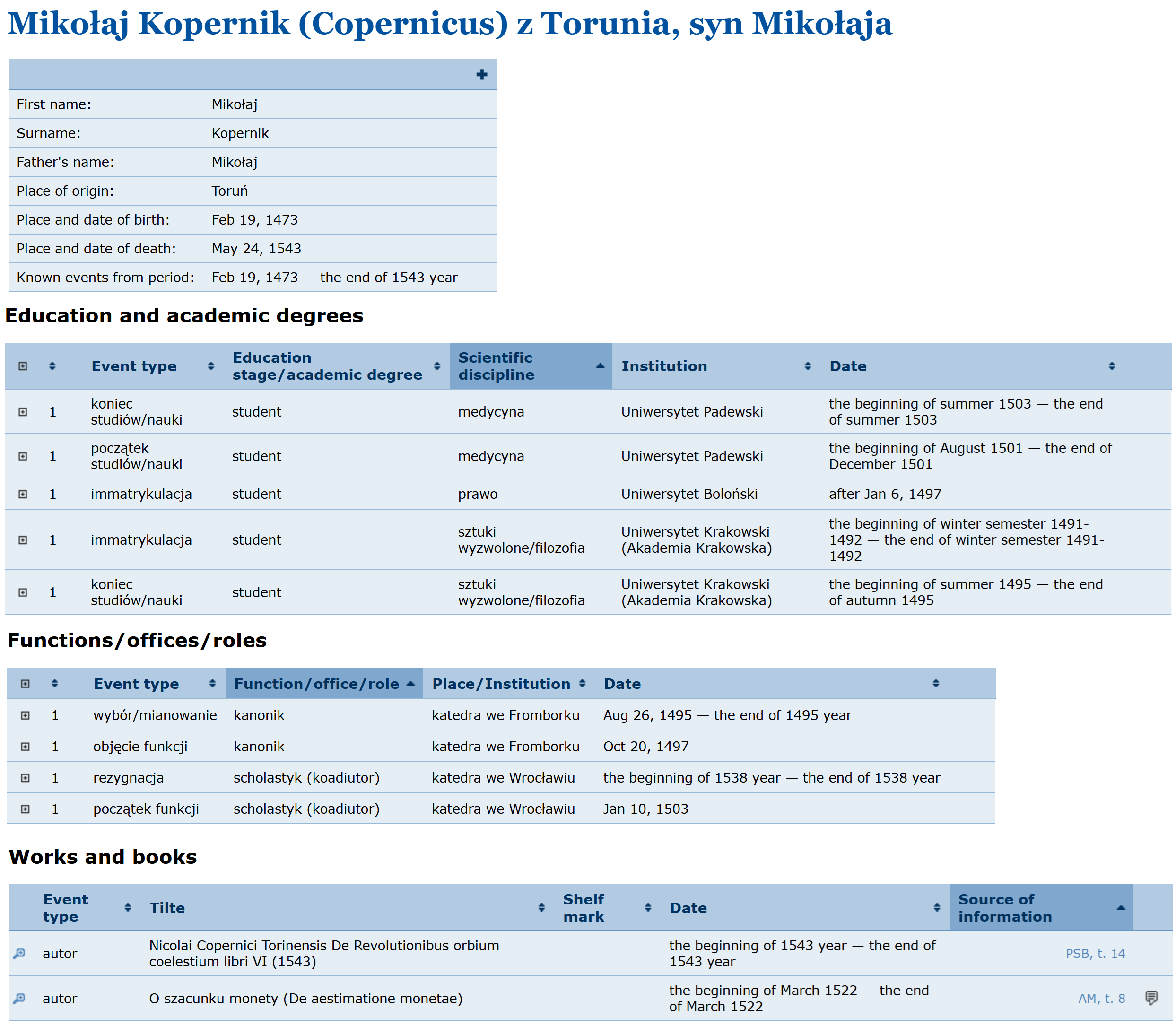}
        \caption{Excerpt of Nicolaus Copernicus' record from CAC.}
        \label{fig:copernicus_cac}
    \end{figure}
    The ongoing development of a second prototype %
    requires %
    more %
    mappings.
    At this stage, records from CAC---an electronic database with around 67,000 records on students and graduates of the University of Kraków during the period 1364-1780 (see Fig.~\ref{fig:copernicus_cac} for an excerpt of the record for Nicolaus Copernicus)---are to be linked with ALMA, an integrated system for the management of around 9 million bibliographic records of BJ, and the MUJ system.
    The basis for the reconciliation process is the name and surname present in the personal records.
    The precision of the match can later be evaluated given temporal information, including date of birth, date of death and date of the early recorded event.
    The latter temporal properties are always present for every CAC record, however ALMA and MUJ records do not necessarily have such information.

    \begin{table}[t]
        \centering
        \caption{Samples of personal heading correspondences between CAC and ALMA.}
        \label{tab:cac_alma_name}
        \begin{tabular}{l l}
            \hline
            CAC heading                    & ALMA heading                    \\
            \hline
            Marycjusz, Szymon              & Maricjusz, Szymon               \\
            Najmanowicz, Jakub             & Naymanowic, Jakub               \\
            Noskowicz, Jan                 & Noskowic, Jan                   \\
            Ocko, Wojciech                 & Oczko, Wojciech                 \\
            Pluciński, Franciszek Hieronim & Plucieński, Franciszek Hieronim \\
            Rey, Mikołaj                   & Rej, Mikołaj                    \\
            Śmieszkowicz, Wawrzyniec       & Śmieszkowic, Wawrzyniec         \\
            \hline
        \end{tabular}
    \end{table}

    While an exact match on names and surnames might seem sufficient for reconciling personal entities across databases, preliminary analysis reveals inconsistencies between CAC and ALMA.
    Table~\ref{tab:cac_alma_name} demonstrates cases where the same individual is represented differently, preventing exact matching from correctly linking these records.
    To address this issue---where string representations diverge despite referring to the same entity---we evaluate different string similarity algorithms to enable more accurate fuzzy matching.

    \begin{figure}[tp]
        \centering
        \includegraphics[width=\linewidth]{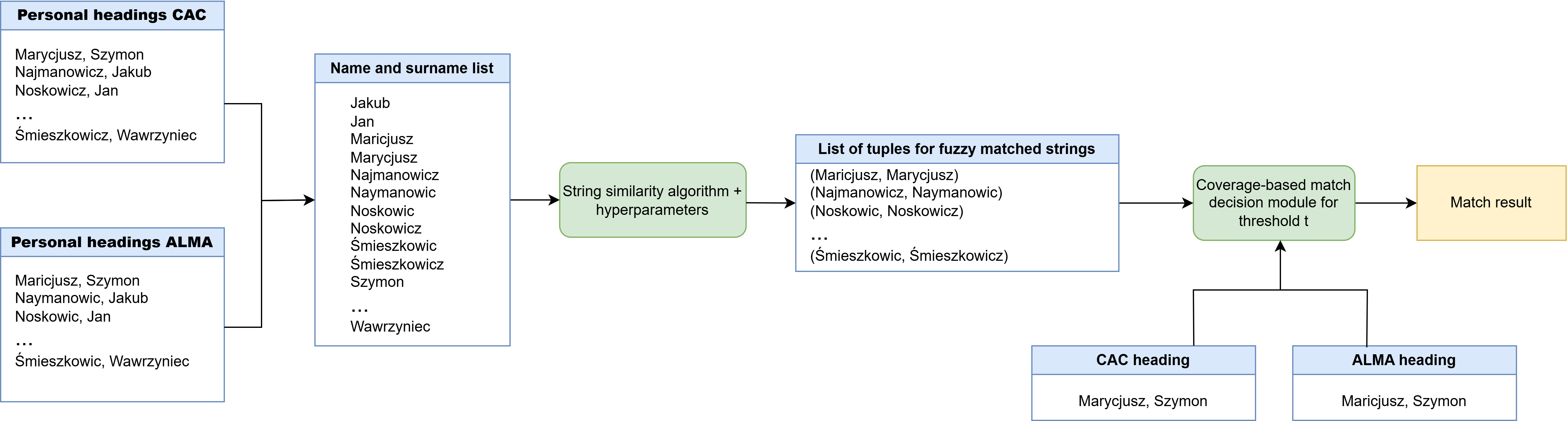}
        \caption{String similarity-based reconciliation process.}
        \label{fig:diagram_match}
    \end{figure}

    The evaluation of the string similarity algorithms was based on the following reconciliation process. We (i) extract and normalize personal headings from both systems into comparable name--surname strings, (ii) compute pairwise similarities to generate candidate correspondences, and (iii) accept a reconciliation only when the evidence provided by the matched name components satisfies a coverage-based decision criterion. Fig.~\ref{fig:diagram_match} presents a diagram of the string similarity-based reconciliation process. Visible from the diagram are three factors that influence in the efficiency of the reconciliation process: the choice of string similarity algorithm, the hyperparameters and the decision threshold.
    Drawing from~\cite{Bryer2021_analysis,kouki2019_er}, we chose the following algorithms for evaluation:

    \begin{itemize}
        \item \textbf{Daitch-Mokotoff}: A phonetic algorithm designed to match surnames with similar pronunciation, especially in Slavic and Yiddish contexts.
        \item \textbf{Beider-Morse}: An improved phonetic matching algorithm that accounts for linguistic and geographic origins of names.
        Two hyperparameters are evaluated: \texttt{approx} and \texttt{exact}, which control the level of strictness in %
        matching.
        \item \textbf{Levenshtein distance}: Measures the minimum number of single-character edits (insertions, deletions, substitutions) needed to transform one string into another.
        It is evaluated in both normalized and absolute versions, and with different values of $n$ for determining whether a pair of strings is considered a match.
        \item \textbf{Jaro-Winkler similarity}: A string comparison metric that %
        prefers matching prefixes and fewer transpositions, favoring short, similar strings.
        Different values of $n$ are evaluated to determine whether a pair of strings qualifies as a match~\cite{wang2017efficient}.
    \end{itemize}

    Since personal names often comprise multiple components (e.g., given names, surnames, prefixes), we introduce an additional coverage %
    score in the matching workflow.
    It compares the proportion of matched components relative to the total number of components in both headings, i.e., %
    the value is
    calculated using the Dice-S\o rensen coefficient. %
    Thus, the coverage threshold is a minimum required value of the coverage score %
    that a pair of names must reach to be considered a match.
    For instance, consider the names \emph{``Jan Crell''} and \emph{``Jean Baptiste Corneille''} with
    the only match: \emph{``Jan''} corresponding to \emph{``Jean''}, %
    while the other components do not match.
    Using the Dice--S\o rensen coefficient, the coverage score is calculated as:
    \[
        \text{Coverage} = \frac{2\,|{\rm matched}|}{|{\rm name1}| + |{\rm name2}|} = \frac{2 \cdot 1}{2 + 3} = 0.4
    \]
    The coverage score for this name pair is 0.4, and if the coverage threshold is set to 0.4 or lower, this pair would be considered a match.
    By using such a threshold, the workflow can effectively capture partial matches in multipart names while avoiding false positives from names that share few or no components.

    \section{Wikidata-based Workflow for Entity Reconciliation Strategy Evaluation}

\begin{figure}[tp]
        \centering
        \includegraphics[width=.8\linewidth]{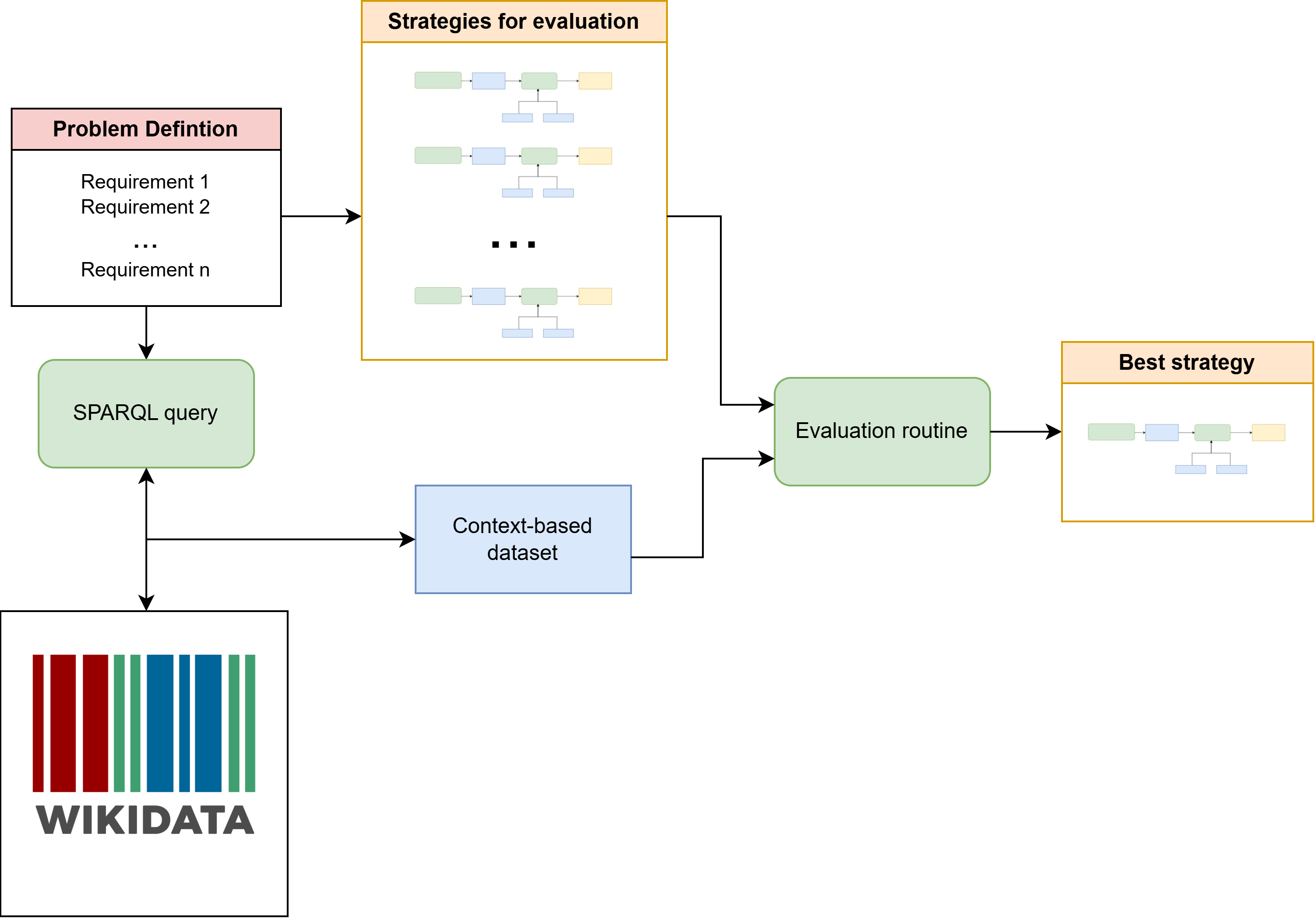}
        \caption{Wikidata-based evaluation workflow.}
        \label{fig:wikidata_final}
    \end{figure}

    As previously highlighted, Wikidata provides an extensive collection of alternative labels that can be retrieved through structured semantic queries.
    These queries enable the creation of curated datasets tailored for downstream processing in customized workflows. In our case, we developed a workflow in which a SPARQL query is formulated from the problem definition to retrieve a context-based dataset from Wikidata, multiple ER strategies are then instantiated over this dataset, and an evaluation routine compares their outputs to select the best-performing strategy.
    Fig.~\ref{fig:wikidata_final} shows the complete workflow for the evaluation of the ER strategies.

    \subsection{The SPARQL Query}

    Having defined the context and the requisites for the ER strategies to be evaluated, the first step in the workflow is to define the query for the retrieval of the aliases' dataset.
    Listing~\ref{lst:sparql_wikidata} presents the defined query against Wikidata SPARQL endpoint\footnote{\url{https://query.wikidata.org/}}.

    \begin{lstlisting}[language=sparql,label={lst:sparql_wikidata},caption={SPARQL query used for Wikidata.},captionpos=b,basicstyle=\ttfamily\scriptsize,float=t
    ]
@@@prefix@@@ @@@wdt@@@: <http://www.wikidata.org/prop/direct/>
@@@prefix@@@ @@@wd@@@:   <http://www.wikidata.org/entity/>
@@@prefix@@@ @@@rdfs@@@: <http://www.w3.org/2000/01/rdf-schema#>
@@@prefix@@@ @@@skos@@@: <http://www.w3.org/2004/02/skos/core#>
@@@prefix@@@ @@@xsd@@@:  <http://www.w3.org/2001/XMLSchema#>

SELECT ?person ?plLabel ?alias
WHERE {
  {
    ?person @@@wdt@@@:P31 @@@wd@@@:Q5 ;
            @@@wdt@@@:P8172 ?key .
  }
  UNION
  {
    ?person @@@wdt@@@:P31 @@@wd@@@:Q5 ;
            @@@wdt@@@:P1343 @@@wd@@@:Q1485141 .
  }
  
  ?person @@@wdt@@@:P569 ?birth ;
          @@@rdfs@@@:label ?plLabel ;
          @@@skos@@@:altLabel ?alias .
  
  FILTER(LANG(?plLabel) = "pl")
  FILTER(LANG(?alias) = "pl")
  FILTER (?birth >= "1264-01-01"^^@@@xsd@@@:dateTime
          && ?birth <= "1770-12-31"^^@@@xsd@@@:dateTime)
}

    \end{lstlisting}

    Three requirements were predefined based on the context of JUHMP %
    for the results of the query:
    (1) the retrieved names should pertain to individuals with a documented connection to Poland or its historical territories;
    (2) the person should have been active or influential within the timeframe of 1364--1780, ensuring relevance to the early modern period;
    (3) the record in Wikidata has to possess at least one main label and one alias.

    For requirement (1), results were queried which contained either an identifier from the Polish Biographical Dictionary\footnote{\url{https://www.psb.pan.krakow.pl/}} (property \textit{P8172}) or a provenance statement indicating the connection to the genealogical database ``The Great Genealogy''\footnote{\url{https://wielcy.pl/}} (property \textit{P1343}; here bound to \textit{Q1485141}).,
    which document the descendants and elites of Central-Eastern Europe, including many historical figures associated with academic, political, and cultural institutions.
    Requirement (2) was implemented through a birthdate filter (property \textit{P569}), restricting results to individuals born between $1264$ and $1770$.
    This temporal boundary ensures coverage of the relevant historical period while accounting for potential variations in recorded birthdates.
    To satisfy requirement (3) the query specifically requested both the primary label (rdfs:label) and at least one alternative label (skos:altLabel) for each entity.
    After removal of possible duplicates, $9793$ pairs of main label and alias were included in the evaluation.

    \subsection{Evaluating Metrics and Results}

    We ran the pipeline from Fig.~\ref{fig:wikidata_final} for all the selected strategies and set of hyperparameters.
    Performance was quantified using three complementary measures: precision, to gauge the accuracy of matches; recall, to assess coverage of true positives;
    and a recall-weighted $\text{F}_2$ score, which gives twice as much importance to recall as to precision when calculating the weighted harmonic mean.
    This prioritization of minimizing false negatives over false positives is significant for alias matching in historical contexts, where missing valid connections (false negatives) carries greater disadvantages than including occasional incorrect matches (false positives)\footnote{In our case we treat string matching as an early, high-recall stage in a multi-stage ER workflow, where false positives can be later easily filtered. The proposed workflow allows for easy configuration of the \(\beta\) value for the \(F_{\beta}\) calculation.}.
    Coverage threshold was carefully calibrated for each strategy through empirical testing to balance sensitivity and specificity in our results.
    The comprehensive performance metrics for all evaluated strategies, including their optimal thresholds, are presented in Table~\ref{tab:name_matching}.

    \begin{table}[t]
        \centering
        \caption{Performance of individual string matching strategies on the out-of-sample evaluation pool (classifier training samples excluded).}
        \label{tab:name_matching}
        \begin{tabular}{l l c c c c}
            \hline
            ID       & Matching strategy                   & Precision      & Recall         & $\text{F}_2$ score & \makecell{Best coverage \\ threshold} \\
            \hline
            LEV-1    & Levenshtein ($n = 1$)               & 0.378          & 0.705          & 0.601              & 0.6                \\
            LEV-2    & Levenshtein ($n = 2$)               & 0.534          & 0.562          & 0.556              & 0.7                \\
            NLEV-0.1 & Normalized Levenshtein ($n = 0.1$)  & 0.489          & 0.574          & 0.555              & 0.6                \\
            NLEV-0.2 & Normalized Levenshtein ($n = 0.2$)  & 0.500          & 0.708          & 0.653              & 0.6                \\
            NLEV-0.3 & Normalized Levenshtein ($n = 0.3$)  & 0.459          & 0.767          & \textbf{0.676}     & 0.6                \\
            NLEV-0.4 & Normalized Levenshtein ($n = 0.4$)  & 0.327          & \textbf{0.854} & 0.646              & 0.6                \\
            NJW-0.1  & Normalized Jaro–Winkler ($n = 0.1$) & 0.440          & 0.760          & 0.664              & 0.6                \\
            NJW-0.2  & Normalized Jaro–Winkler ($n = 0.2$) & \textbf{0.579} & 0.642          & 0.629              & 0.7                \\
            BM-A     & Beider–Morse (approximate)          & 0.423          & 0.715          & 0.629              & 0.6                \\
            BM-E     & Beider–Morse (exact)                & 0.443          & 0.671          & 0.608              & 0.6                \\
            DM       & Daitch–Makotoff                     & 0.289          & 0.834          & 0.605              & 0.6                \\
            \hline
        \end{tabular}
    \end{table}

    As evidenced in Table~\ref{tab:name_matching}, each approach demonstrates unique strengths at their respective optimal thresholds:
    normalized Levenshtein ($n=0.3$) achieves the best balanced performance with an F$_2$-score of $0.676$ at the coverage threshold $0.6$, while Jaro-Winkler ($n=0.2$) shows superior precision ($0.579$) at the coverage threshold $0.7$.
    The purely phonetic Daitch-Mokotoff achieves very high recall ($0.834$), only slightly below normalized Levenshtein with $n = 0.4$ (recall $0.854$), but at the expense of precision at the coverage threshold $0.6$.
    These results suggest that a hybrid system could combine their strengths. %
    Such %
    an ensemble could potentially surpass individual method performance while maintaining the recall-precision balance critical for historical research, particularly when incorporating the coverage thresholds we established for component-wise matching.
    In the following sections we train tree-based ensembles on the coverage scores from all matching strategies.
    On the out-of-sample evaluation pool they achieve global $F_2$ scores that clearly exceed the best single-metric configuration.

    \subsection{Combining String Similarity Strategies}

    Coverage metric calculated for each label-alias pair served as our primary similarity measure for each strategy.
    Building on these individual scores, we explored the potential for machine learning classifiers to combine multiple matching approaches optimally.
    We considered several supervised learning alternatives, however ultimately we focused on tree-based ensembles.
    First, tree-based ensembles such as Random Forest and Gradient-Boosted Decision Trees typically provide strong predictive performance even when trained on relatively limited datasets, often outperforming more complex neural architectures in this regime.
    Second, despite their ensemble structure, these models are widely used in applied machine learning, remain comparatively intuitive, and offer improved interpretability through global feature importance estimates.
    Such importance profiles help reveal which features or matching strategies contribute most to overall classification performance (see~\cite{Aria2021_randomforest}).
    This form of transparency is particularly valuable in semi-supervised entity resolution workflows, where understanding both general patterns and case-specific decisions is essential for effective evaluation and refinement of the model.
    Finally, both Random Forest and Gradient-Boosted Decision Trees are fast to train and evaluate and require only a modest number of hyperparameters, which makes them practical choices for iterative experimentation on large pools of candidate label–alias pairs.

    In addition to the positive label-alias pair, we retrieved from the Wikidata results 71000 negative pairs. From this pool we randomly sampled a balanced subset of $625$ positive and $625$ negative pairs for training and cross-validation of the Random Forest classifier.
    A positive sample corresponds to a correct label-alias pair%
    , while a negative sample corresponds to an incorrect label-alias pair.
    This balanced subset was then used in a stratified 5-fold cross-validation scheme. %
    All remaining label-alias pairs that were not included in the balanced subset were reserved as an out-of-sample evaluation pool and were never used for fitting the classifiers, which prevents leakage between training and evaluation.

    The classifiers were trained using all available metrics from the selected strategies, augmented by two additional features: the number of component strings in the main label and the number of component strings in the alias.
    The hyperparameters of both tree-based ensemble models were tuned by a Bayesian optimisation procedure over predefined search ranges using 3-fold cross-validation.
    Table~\ref{tab:hyperparam_search} summarises the search spaces used for both models.

    \begin{table}[t]
        \centering
        \caption{Hyperparameter ranges used in Bayesian optimisation for %
        ensemble models.}
        \label{tab:hyperparam_search}
        \begin{tabular}{l c c}
            \hline
            \textbf{Parameter}                   & \textbf{Random Forest}       & \makecell{\textbf{Gradient-Boosted}\\\textbf{Decision Trees}}                      \\
            \hline
            Number of trees                      & 100–1000                     & 100–500                         \\
            Maximum depth                        & 5–30                         & 3–10                            \\
            Min. samples to split a node         & 2–20                         & –                               \\
            Min. samples at a leaf               & 1–10                         & –                               \\
            Feature subsampling                  & \texttt{sqrt}, \texttt{log2} & –                               \\
            Learning rate                        & –                            & 0.01–0.30 (log-uniform)         \\
            Subsample ratio (rows)               & –                            & 0.6–1.0                         \\
            Subsample ratio (columns)            & –                            & 0.6–1.0                         \\
            Class-weight factor (positive class) & –                            & 1–6                             \\
            \hline
        \end{tabular}
    \end{table}

    In the inner loop we used the F$_1$ score as the optimisation objective, because it is directly supported by the optimisation library and provides a threshold-independent balance between precision and recall that correlates well with the F$_2$ score used in our final evaluation.
    During training of the Gradient-Boosted Decision Trees the underlying implementation minimizes logarithmic loss at each boosting step, as required by the library, while model selection across hyperparameter configurations still relies on cross-validated F$_1$.
    Since F$_1$ and F$_2$ are both harmonic means of precision and recall, with F$_2$ placing more weight on recall, we empirically observed that hyperparameter settings that perform well under F$_1$ also tend to perform well under the recall-weighted F$_2$ score adopted as our main evaluation measure.

    After fitting a classifier in a given fold, we evaluated a small grid of decision thresholds on the predicted probabilities.
    The grid of thresholds was restricted to values between $0.35$ and $0.50$ in steps of $0.05$, based on preliminary calibration experiments indicating that this interval offers a good trade-off between precision and recall:
    lower thresholds led to an unsustainable growth in false positives, while higher thresholds rapidly reduced recall.
    Importantly, the evaluation pool was only used for this final assessment of decision thresholds and was never used for model fitting or hyperparameter tuning, which ensures that there is no data leakage between training and evaluation.

    For each threshold we computed two groups of metrics.
    First, on the balanced validation subset of the current fold we calculated the F$_2$ score and accuracy, which quantify how well the model separates positive and negative pairs under that decision rule.
    Second, we applied the same threshold to the large out-of-sample evaluation pool that contains all label–alias pairs never used in training or validation.
    In this case we treated the predicted positive pairs as a set and compared it with the reference set of correct label–alias pairs, obtaining set-based precision, recall and F$_2$ by counting true positives, false positives and false negatives at the pair level.

    For each fold we selected the threshold that maximised the global F$_2$ score on the evaluation pool.
    This choice is consistent with our overall design goal of prioritising recall over precision in historical alias matching, that is, preferring to avoid missing valid connections even at the cost of accepting a limited number of spurious matches.

    \subsection{Results for Tree-based Ensembles}

    The cross-validated results in Tables~\ref{tab:rf_thresholds} and~\ref{tab:xgb_thresholds} show that both tree-based ensemble models achieve stable performance across the examined decision thresholds %
    with
    the best trade-off on the out-of-sample evaluation pool %
    obtained at threshold $\tau = 0.45$. %
    XGBoost attains slightly higher global F$_2$ scores than the Random Forest at $\tau = 0.35$, $0.40$ and $0.50$, and generally offers marginally higher precision, whereas the Random Forest tends to achieve slightly higher recall.
    In applications that place a strong emphasis on avoiding missed aliases, operating at lower thresholds such as $\tau \in [0.35, 0.40]$ may therefore be preferable, at the cost of accepting more false positives.
    Conversely, if limiting the number of false positives is more important, a stricter threshold such as $\tau = 0.50$ yields the highest precision.
    As a default operating point, however, $\tau = 0.45$ provides a robust compromise that maximises global F$_2$ and is well-supported by both models.

    \begin{table}[t]
        \centering
        \caption{Random Forest classifier: cross-validated performance for different decision thresholds (mean $\pm$ standard deviation over 5 folds).}
        \label{tab:rf_thresholds}
        \begin{tabular}{lcccc}
            \hline
            \multirow{2}{*}{Metric} & \multicolumn{4}{c}{Decision threshold $\tau$} \\
            \cline{2-5}
                  & 0.35                       & 0.40              & 0.45                       & 0.50                       \\
            \hline
            \multicolumn{5}{l}{\textit{Validation subset}} \\
            F$_2$ score & \textbf{0.887 $\pm$ 0.019} & 0.880 $\pm$ 0.023 & 0.867 $\pm$ 0.020          & 0.862 $\pm$ 0.026          \\
            Accuracy    & 0.843 $\pm$ 0.011          & 0.850 $\pm$ 0.020 & 0.856 $\pm$ 0.011          & \textbf{0.861 $\pm$ 0.019} \\
            \hline
            \multicolumn{5}{l}{\textit{Out-of-sample evaluation pool}} \\
            Precision   & 0.483 $\pm$ 0.079          & 0.554 $\pm$ 0.082 & 0.649 $\pm$ 0.023          & \textbf{0.683 $\pm$ 0.026} \\
            Recall      & \textbf{0.825 $\pm$ 0.020} & 0.805 $\pm$ 0.023 & 0.775 $\pm$ 0.005          & 0.752 $\pm$ 0.012          \\
            F$_2$ score & 0.718 $\pm$ 0.018          & 0.734 $\pm$ 0.016 & \textbf{0.745 $\pm$ 0.007} & 0.737 $\pm$ 0.009          \\
            \hline
        \end{tabular}
    \end{table}

    \begin{table}[t]
        \centering
        \caption{XGBoost (gradient-boosted tree classifier): cross-validated performance for different decision thresholds (mean $\pm$ standard deviation over 5 folds).}
        \label{tab:xgb_thresholds}
        \begin{tabular}{lcccc}
            \hline
            \multirow{2}{*}{Metric} & \multicolumn{4}{c}{Decision threshold $\tau$} \\
            \cline{2-5}
                  & 0.35                       & 0.40              & 0.45                       & 0.50                       \\
            \hline
            \multicolumn{5}{l}{\textit{Validation subset}} \\
            F$_2$ score & \textbf{0.894 $\pm$ 0.022} & 0.882 $\pm$ 0.017 & 0.871 $\pm$ 0.027          & 0.865 $\pm$ 0.024          \\
            Accuracy    & 0.851 $\pm$ 0.012          & 0.860 $\pm$ 0.008 & 0.864 $\pm$ 0.014          & \textbf{0.865 $\pm$ 0.016} \\
            \hline
            \multicolumn{5}{l}{\textit{Out-of-sample evaluation pool}} \\
            Precision   & 0.493 $\pm$ 0.068          & 0.597 $\pm$ 0.057 & 0.656 $\pm$ 0.025          & \textbf{0.682 $\pm$ 0.011} \\
            Recall      & \textbf{0.823 $\pm$ 0.018} & 0.794 $\pm$ 0.013 & 0.770 $\pm$ 0.008          & 0.758 $\pm$ 0.010          \\
            F$_2$ score & 0.722 $\pm$ 0.014          & 0.743 $\pm$ 0.011 & \textbf{0.744 $\pm$ 0.006} & 0.742 $\pm$ 0.007          \\
            \hline
        \end{tabular}
    \end{table}

\begin{figure}[t]
        \centering
        \begin{minipage}{0.32\textwidth}
            \centering
            \includegraphics[width=\linewidth]{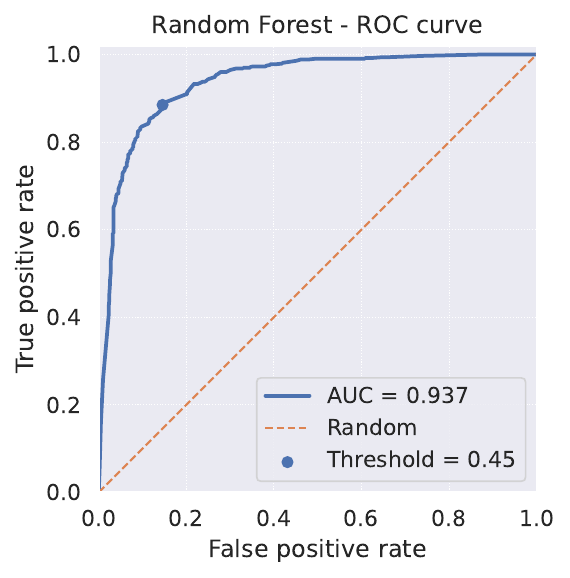}
            {\small (a) Random Forest}
        \end{minipage}
        \hfill
        \begin{minipage}{0.32\textwidth}
            \centering
            \includegraphics[width=\linewidth]{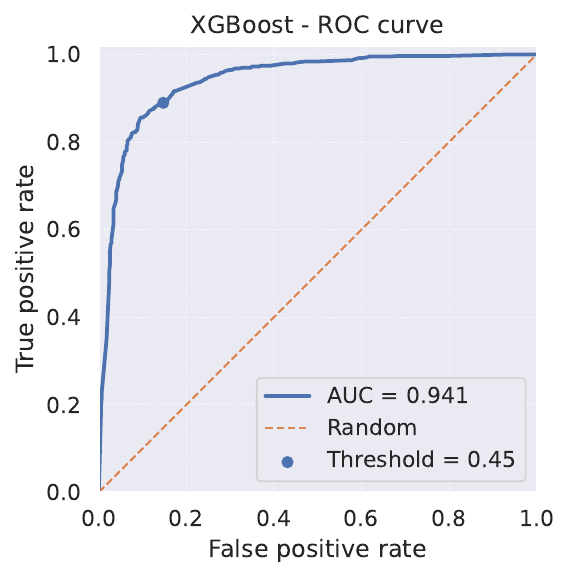}
            {\small (b) XGBoost}
        \end{minipage}
        \hfill
        \begin{minipage}{0.32\textwidth}
            \centering
            \includegraphics[width=\linewidth]{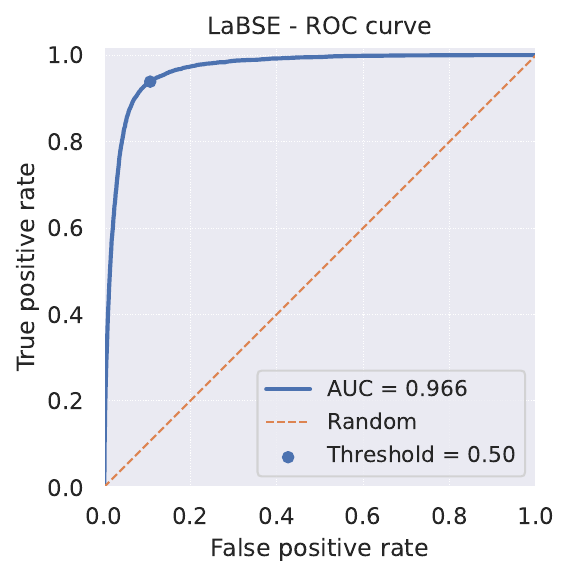}
            {\small (c) LaBSE (fine-tuning on the limited subset)}
        \end{minipage}
        \caption{Receiver operating characteristic (ROC) curves for the two ensemble classifiers (a \& b) and Transformer-based model (c) on the out-of-sample evaluation pool. }
        \label{fig:roc_similarity}
    \end{figure}

    Figure~\ref{fig:roc_similarity} presents receiver operating characteristic (ROC) curves for %
    both models evaluated on the out-of-sample pool of label-alias pairs.
    They achieve high discriminative performance, with areas under the curve (AUC) of $0.937$ for the Random Forest and 0.941 for XGBoost, which is consistent with the strong F$_2$ scores reported above.
    The curves are very similar, and the selected operating threshold $\tau = 0.45$ lies close to the optimal value of each ROC curve, confirming that this setting offers a reasonable balance between true positive and false positive rates.

    Across the examined thresholds, the best configurations of the Random Forest and XGBoost classifiers achieve global F$_2$ scores on the out-of-sample evaluation pool that clearly exceed those of any individual matching strategy reported in Table~\ref{tab:name_matching},
    confirming the benefit of combining complementary similarity features.
    Moreover, the optimal global F$_2$ scores of the two ensemble models at threshold $\tau = 0.45$ are almost identical, which suggests that, for the current set of features, both models operate in a very similar performance regime.
    This indicates that substantial further improvements are more likely to come from enriching the similarity representation, for example with semantic or contextual features, rather than from switching to more complex classification architectures.

    \subsection{Results for the Transformer-based Model}
    To assess the Transformer-based approach, we conducted the evaluation in two stages.
    First, to ensure direct comparability with the tree-based ensembles, we fine-tuned the LaBSE model using the exact same limited balanced subset of $1,250$ label--alias pairs (Table~\ref{tab:labse_smaller_finetune_thresholds}).
    In this restricted data regime, the semantic model demonstrates a clear advantage in identifying valid matches.
    At the optimal threshold of $\tau = 0.50$, LaBSE achieves a global F$_2$ score of $0.838 \pm 0.003$ on the out-of-sample evaluation pool, surpassing the best tree-based result (XGBoost) by approximately $0.09$.
    This improvement is driven entirely by a massive increase in recall ($0.938 \pm 0.003$ compared to $0.770$ for XGBoost).
    It is worth noting that at this strict data limit, the neural model sacrifices some precision ($0.587$) compared to the tree ensembles ($0.656$) to maximise coverage.
    Nevertheless, the superior overall discriminative power is visually confirmed by the receiver operating characteristic curve in Figure~\ref{fig:roc_similarity}~(c), where the model reaches an AUC of $0.966$.

    \begin{table}[t]
        \centering
        \caption{LaBSE: cross-validated performance (fine-tuning on the limited balanced subset) for different decision thresholds (mean $\pm$ standard deviation over 5 folds).}
        \label{tab:labse_smaller_finetune_thresholds}
        \begin{tabular}{lcccc}
            \hline
            \multirow{2}{*}{Metric} & \multicolumn{4}{c}{Decision threshold $\tau$} \\
            \cline{2-5}
                  & 0.35                       & 0.40              & 0.45              & 0.50                       \\
            \hline
            \multicolumn{5}{l}{\textit{Validation subset}} \\
            F$_2$ score & 0.732 $\pm$ 0.021          & 0.769 $\pm$ 0.021 & 0.804 $\pm$ 0.008 & \textbf{0.812 $\pm$ 0.021} \\
            Accuracy    & 0.763 $\pm$ 0.018          & 0.814 $\pm$ 0.024 & 0.855 $\pm$ 0.012 & \textbf{0.886 $\pm$ 0.007} \\
            \hline
            \multicolumn{5}{l}{\textit{Out-of-sample evaluation pool}} \\
            Precision   & 0.383 $\pm$ 0.004          & 0.448 $\pm$ 0.005 & 0.517 $\pm$ 0.005 & \textbf{0.587 $\pm$ 0.005} \\
            Recall      & \textbf{0.982 $\pm$ 0.001} & 0.972 $\pm$ 0.002 & 0.958 $\pm$ 0.002 & 0.938 $\pm$ 0.003          \\
            F$_2$ score & 0.748 $\pm$ 0.003          & 0.787 $\pm$ 0.003 & 0.818 $\pm$ 0.002 & \textbf{0.838 $\pm$ 0.003} \\
            \hline
        \end{tabular}
    \end{table}

    \begin{table}[t]
        \centering
        \caption{LaBSE: cross-validated performance (fine-tuning on the full training dataset) for different decision thresholds (mean $\pm$ standard deviation over 5 folds).}
        \label{tab:labse_big_finetune_thresholds}
        \begin{tabular}{lcccc}
            \hline
            \multirow{2}{*}{Metric} & \multicolumn{4}{c}{Decision threshold $\tau$} \\
            \cline{2-5}
                  & 0.35                       & 0.40                       & 0.45              & 0.50                       \\
            \hline
            \multicolumn{5}{l}{\textit{Validation subset}} \\
            F$_2$ score & 0.898 $\pm$ 0.012          & \textbf{0.901 $\pm$ 0.010} & 0.897 $\pm$ 0.012 & 0.888 $\pm$ 0.013          \\
            Accuracy    & 0.944 $\pm$ 0.004          & 0.954 $\pm$ 0.003          & 0.960 $\pm$ 0.004 & \textbf{0.962 $\pm$ 0.004} \\
            \hline
            \multicolumn{5}{l}{\textit{Out-of-sample evaluation pool}} \\
            Precision   & 0.731 $\pm$ 0.007          & 0.775 $\pm$ 0.009          & 0.808 $\pm$ 0.008 & \textbf{0.835 $\pm$ 0.006} \\
            Recall      & \textbf{0.967 $\pm$ 0.004} & 0.954 $\pm$ 0.004          & 0.940 $\pm$ 0.002 & 0.919 $\pm$ 0.006          \\
            F$_2$ score & 0.908 $\pm$ 0.003          & \textbf{0.912 $\pm$ 0.001} & 0.910 $\pm$ 0.002 & 0.901 $\pm$ 0.005          \\
            \hline
        \end{tabular}
    \end{table}

    In the second stage, we investigated the upper performance bound of the method by leveraging the full training dataset.
    We fine-tuned the model on 85\% of the available data (reserving $15\%$ for the final evaluation),
    allowing %
    better adaptation %
    to the nuances of historical entity resolution.
    Table~\ref{tab:labse_big_finetune_thresholds} summarises these results.
    With sufficient data, the %
    model exhibits a dramatic performance boost, achieving a global F$_2$ score of $0.912 \pm 0.001$ at a threshold of $\tau = 0.40$.
    This score is driven by an exceptional recall of $0.954 \pm 0.004$ combined with a significantly improved precision of $0.775 \pm 0.009$.
    Compared to the initial tree-based baselines, the fully fine-tuned LaBSE model improves the F$_2$ score by approximately $0.17$ and recall by over $0.18$, while simultaneously maintaining significantly higher precision.
    This discriminative power is further evidenced by the area under the ROC curve (AUC), which reached $0.986$ in this expanded data regime. %

    These findings indicate that while LaBSE is competitive on small datasets (prioritising recall), it is highly scalable and achieves high precision only when provided with larger training corpora.
    However, this performance comes with notable trade-offs.
    The LaBSE model requires significantly higher computational resources; for instance, the full fine-tuning process required 45 minutes and 42 seconds on dual NVIDIA RTX A5500 GPUs, whereas tree-based models train in seconds.
    Furthermore, the neural approach lacks the intrinsic interpretability offered by the Random Forest classifier.

    \subsection{Random Forest under a Reduced Feature Set}
    Given the almost indistinguishable global F$_2$ performance of the two ensemble models, in the final step we treated the Random Forest as a representative classifier for a more detailed feature analysis.
    We were particularly interested in whether comparable performance could be maintained when the model is restricted to a smaller, carefully selected subset of similarity features, which would reduce computational costs and improve interpretability.
    In a subsequent experiment, we evaluated the classifier using a reduced feature set composed of one metric from each of four methods (Levenshtein, Jaro-Winkler, Beider-Morse, and Daitch–Mokotoff), along with the two component strings–based features.
    There were $24$ different combinations of metrics.
    We used fixed $500$ positive and $500$ negative samples of label–alias pairs for training.
    This setup allowed us to assess the classifier's performance under constrained input conditions.
    If the model yields strong results using only a limited set of features, it suggests two key advantages:
    (1) for larger datasets, it may not be necessary to compute the full coverage metrics across all hyperparameters for each strategy---a process that can be computationally expensive and time-consuming; and
    (2) using fewer features enhances explainability, as the decision process becomes easier to trace and interpret, making it more straightforward to understand how each individual metric contributes to specific predictions.

    \begin{table}[t]
        \centering
        \caption{Performance of the Random Forest classifier for selected metric subsets on the out-of-sample evaluation pool.}
        \label{tab:rf_comparison}
        \begin{tabular}{lccc}
            \hline
            Configuration               & Precision      & Recall         & F$_2$ score    \\
            \hline
            NLEV-0.3, NJW-0.2, BM-E, DM & 0.602          & 0.785          & \textbf{0.740} \\
            NLEV-0.3, NJW-0.2, BM-A, DM & 0.612          & 0.780          & 0.739          \\
            LEV-2, NJW-0.2, BM-A, DM    & 0.587          & \textbf{0.787} & 0.737          \\
            NLEV-0.2, NJW-0.2, BM-E, DM & 0.590          & 0.785          & 0.736          \\
            NLEV-0.2, NJW-0.2, BM-A, DM & 0.589          & 0.785          & 0.736          \\
            All metrics                 & \textbf{0.659} & 0.755          & 0.733          \\
            \hline
        \end{tabular}
    \end{table}

    Table~\ref{tab:rf_comparison} presents the results for the classifier using the five best-performing metric combinations alongside the classifier trained with all available metrics.
    It is evident that the trained Random Forest classifier significantly outperforms any individual matching strategy by effectively leveraging their complementary strengths.
    Furthermore, the comparison of different strategies for feature selection for the Random Forest classifier shows that performance across the top combinations is notably consistent, with only marginal differences in precision, recall, and F$_2$ scores.
    Interestingly, the classifier leveraging all metrics achieves a slightly higher precision but shows a small trade-off in recall compared to the selected combinations.
    The results suggest that a carefully selected subset of metrics can achieve comparable classification results. This reduction simplifies the model and enhances explainability without significant loss in performance.

    \section{Conclusion}
This paper %
presented a Wikidata-based workflow for evaluating different ER strategies.
We %
demonstrated how the richness and comprehensiveness of Wikidata can support the creation of dedicated datasets for context-aware evaluation.
We %
reported performance metrics: precision, recall, and F$_2$ score for reconciliation pipelines based on various string similarity algorithms.
Furthermore, we demonstrated that supervised ensembles, specifically Random Forest and Gradient-Boosted Decision Trees (XGBoost), consistently outperform individual metrics in terms of the $\text{F}_2$ score.
Comparison with a fine-tuned multilingual Transformer (LaBSE) revealed that while semantic models maximize recall, tree-based classifiers offer a superior balance of precision, computational efficiency, and explainability, particularly under limited data regimes.

Importantly, we conceptualize string matching as an independent, early stage in a broader multi-stage ER workflow. Wikidata's semantic structure was instrumental in constructing a representative validation dataset, particularly by enabling temporal filtering via birth dates and a Poland-oriented selection through relevant metadata.
At the same time, we acknowledge that additional Wikidata properties (e.g., place of birth, occupation, educated at) offer promising opportunities for precision refinement in later ER stages.
However, because this paper focuses on string matching as a modular component, we intentionally abstracted from such additional filters to preserve generalizability across domains; integrating these semantic cues for multi-stage disambiguation remains an important direction for future work.

While we have demonstrated the advantages of combining multiple matching strategies through supervised learning, a longer-term study is necessary to assess the generalizability of this approach across different domains, entity types, and languages.
This could be achieved by exploring larger datasets and extending the comparison to other semantic architectures, such as mBERT, XLM-R, or SoftTF-IDF.
Future work should also focus on rigorous statistical validation to further quantify the reliability of observed differences, especially regarding the performance gap between lightweight ensembles and deep neural models.
Further evaluation would also benefit from considering additional operational details, such as normalization of diacritics and historical variants, as well as scalability considerations.
Such extended studies can also help to clarify the reason why certain combinations yield better results---highlighting the intricacies behind the complementary nature of different strategies and providing deeper insight into their respective contributions to classification performance.
Another objective for future research is the development and release of a comprehensive benchmark dataset dedicated to historical entity reconciliation, potentially enriched with challenging negative samples and cross-lingual pairs.

Finally, this work underscores the value of Wikidata as a central resource for supporting the design, evaluation, and deployment of algorithms aimed at enhancing interoperability.
Its multilingual, structured, and continuously updated nature makes it an ideal source of curated datasets for different domains, including, but not limited to, cultural heritage.
Moreover, the open nature of Wikidata allows the reproduction of the dataset of label--alias pairs by executing the SPARQL queries provided in this study.
This facilitates transparency and enables usage of the curated corpus as a benchmark dataset for future research on entity reconciliation in historical contexts, allowing for consistent evaluation of future solutions.

    \begin{credits}
        \subsubsection{\ackname}
        This publication was funded by a flagship project ``CHExRISH: Cultural Heritage Exploration and Retrieval with Intelligent Systems at Jagiellonian University'' under the Strategic Programme Excellence Initiative at Jagiellonian University.
        The research for this publication has been supported by a grant from the Priority Research Area DigiWorld under the Strategic Programme Excellence Initiative at Jagiellonian University.
        Contribution of Maciej Mozolewski for the research for this publication has been supported by a grant from the Priority Research Area (DigiWorld) under the Mark Kac Center for Complex Systems Research Strategic Programme Excellence Initiative at Jagiellonian University.

        This publication benefited from the use of language models---gpt-4o, gpt-4o-mini, gpt-5.1, DeepSeek-V3 and Gemini 2.5/3.0 Pro---to support proofreading, enhance readability, and assist in code generation and refactoring.
        All generated text and code were reviewed and edited, and the authors take full responsibility for the publication's content.

        \subsubsection*{Supplementary materials statement}
        Code and data supporting this study are available at: \url{https://github.com/luizdovalle2/ER-Wikidata-WF}

        \subsubsection{\discintname}
        The authors have no competing interests to declare that are
        relevant to the content of this article.
    \end{credits}

    \bibliographystyle{splncs04}
    \bibliography{local,er,deep}

\end{document}